\documentclass[letterpaper]{article}

\usepackage[T1]{fontenc}
\usepackage{geometry}
\usepackage{gensymb}
\usepackage{setspace}

\usepackage[style=chem-acs, articletitle=true]{biblatex}
\usepackage{graphicx}
\usepackage{float}
\newfloat{scheme}{htbp}{los}
\floatname{scheme}{Scheme}
\floatname{chart}{Chart}
\newfloat{graph}{htbp}{loh}
\usepackage{amsmath}
\DeclareMathOperator*{\argmax}{arg\,max}

\usepackage{chemformula} % Formulas using \ch{}
\usepackage[version = 4]{mhchem} % Formulas using \ce{}
\usepackage{booktabs}

\usepackage{xr}
\usepackage{authblk}
\author[1]{Nicholas Casetti}
\author[1,2,*]{Connor W. Coley}
\affil[1]{Department of Chemical Engineering, Massachusetts Institute of Technology, Cambridge, Massachusetts 02139, United States}
\affil[2]{Department of Electrical Engineering and Computer Science, Massachusetts Institute of Technology, Cambridge, Massachusetts 02139, United States}

\title{Sparse Mixture of Experts for Accelerating Machine-Learned Interatomic Potentials}
\date{*Email: ccoley@mit.edu}

\begin{document}

\maketitle

\begin{abstract}
Machine-learned interatomic potentials (MLIPs) enable atomistic simulations at a fraction of the cost of electronic structure calculations, but the growing computational demands of increasingly capable models limit the scale and duration of simulations. Sparse mixture-of-experts (MoE) architectures offer a way to increase model capacity without proportionally increasing inference cost. Here, we develop a sparse MoE graph-free transformer MLIP by converting the feed-forward layers of a trained dense model into smaller experts, routing each atom to a single expert per layer. We investigate fixed routing based on chemical element and learned routing with auxiliary-loss-free load balancing. Trained on the OMol25 dataset, the element-routed model recovers 81\% of the force accuracy improvement achieved by increasing dense model size from 218M to 1.28B parameters, while running 4.3 times faster than the larger model and only 3\% slower than the smaller one. Element routing outperforms learned routing, particularly for abundant chemical elements. In molecular dynamics, the sparse model maintains stability comparable to the larger dense model and reproduces the thermal unfolding behavior of a gas-phase polyalanine helix. These results demonstrate that sparse expert routing can substantially improve the accuracy–efficiency tradeoff of MLIPs, enabling greater model capacity without a proportional increase in inference cost.
\end{abstract}

\section{Introduction}

Machine-learned interatomic potentials (MLIPs) have become an important tool for atomistic simulation because they reproduce energies and forces from electronic structure calculations at a small fraction of their cost \cite{behler_generalized_2007}. These models have enabled simulation of a wide range of chemical systems, including biomolecules, electrolytes, and transition metal complexes \cite{unke_biomolecular_2024, kovacs_mace-off_2025, cho_benchmarking_2026, amin_distilling_2026, manoj_accelerating_2026}. Recent advances have been driven by the availability of increasingly large and chemically diverse training datasets. For example, OMol25 contains over 100 million density functional theory calculations spanning a broad range of molecular chemistries \cite{levine_open_2025}. Foundation models trained on these datasets have demonstrated increasingly broad applicability \cite{wood_uma_2026, fu_learning_2025}, but growing capacity typically comes with greater inference costs, limiting the length and scale of the simulations they can support.

\begin{figure}[!htbp]
    \centering
    \includegraphics[width=\textwidth]{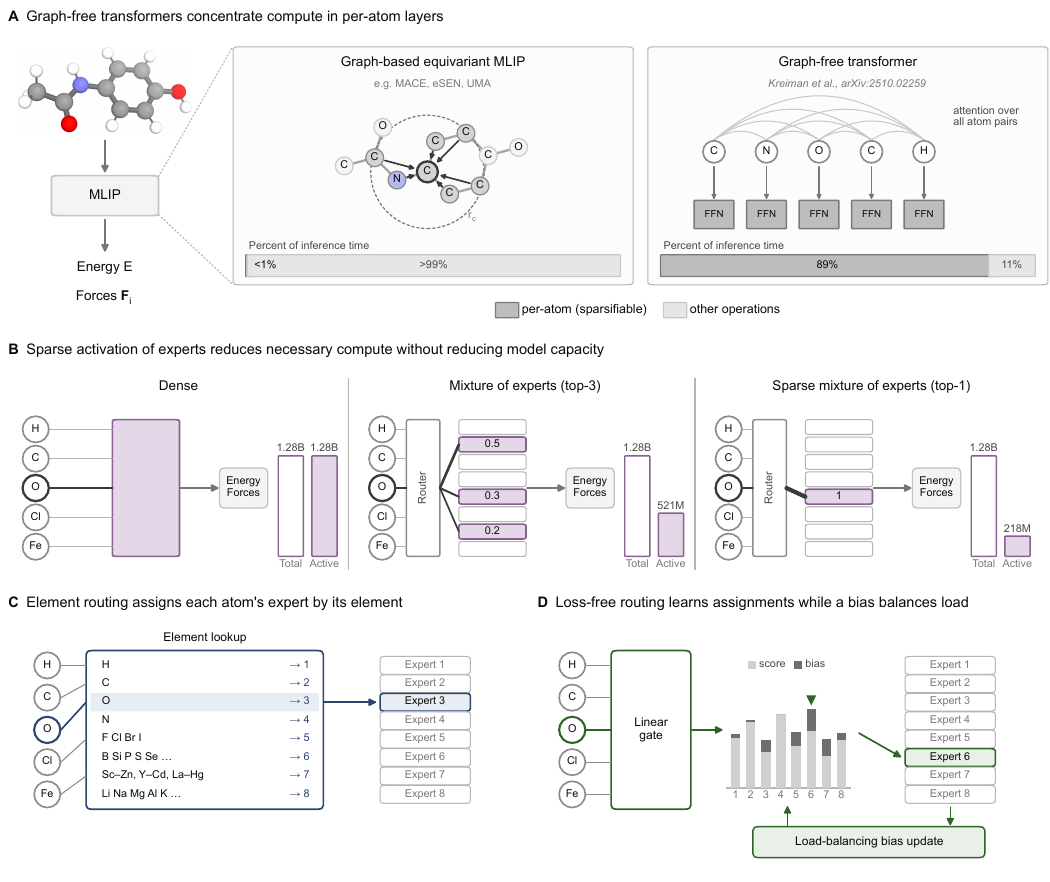}
    \caption{Sparse mixture-of-experts routing enables efficient inference in graph-free transformer MLIPs. \textbf{A} Comparison of graph-based equivariant MLIPs, which perform computation over neighboring atoms, and graph-free transformers, which use global attention and per-atom feed-forward networks. The bars show the fraction of inference time spent in atom-wise operations that can be sparsified and other operations (Section~S5). \textbf{B} Dense, top-3 mixture-of-experts, and top-1 sparse mixture-of-experts architectures with approximately equal total parameter counts but different numbers of active parameters per atom; eight experts are shown for illustrative purposes only. \textbf{C} Element routing assigns atoms to experts according to their chemical element, resulting in uneven expert utilization due to the elemental composition of the training dataset. \textbf{D} Learned routing assigns atoms to experts using scores computed from their representations, with a load-balancing bias updated during training to encourage near-uniform expert utilization.}
    \label{fig:intro}
\end{figure}

Several strategies have been developed to reduce the inference cost of MLIPs, including removing rotational equivariance \cite{rhodes_orb-v3_2025, kreiman_transformers_2026}, developing specialized GPU kernels \cite{wood_uma_2026, kabylda_so3lr_2026}, and distilling large models into smaller ones \cite{amin_towards_2025}. While these approaches can accelerate inference, conventional dense architectures apply the same network parameters to every atom, requiring the full model to be evaluated for each prediction. In language modeling, sparse mixture-of-experts (MoE) architectures address this limitation by routing each token to a small subset of expert subnetworks, decoupling total model capacity from the computation required for each prediction \cite{shazeer_outrageously_2017, lepikhin_gshard_2020, fedus_switch_2022}. MoE approaches have recently been introduced to MLIPs through either merging experts into a single set of weights for each system \cite{wood_uma_2026} or assigning atoms to experts based on their chemical element \cite{liu_mixture_2026, zhou_breaking_2026}. However, these approaches have not yet used sparse per-atom routing to accelerate inference, in part because most modern MLIPs use graph-based architectures that spend most of their computation propagating information between neighboring atoms through message passing (Figure~\ref{fig:intro}A). Since these operations act on pairs of atoms, routing individual atoms to a subset of the model's parameters will not accelerate them, which limits the potential for overall inference acceleration. Recently, \citeauthor{kreiman_transformers_2026} introduced a graph-free transformer MLIP that replaces local message passing with global attention over atoms \cite{kreiman_transformers_2026}. This architecture concentrates much of its computation in per-atom feed-forward layers. These layers can be sparsified independently for each atom, providing a promising opportunity to accelerate MLIP inference (Figure~\ref{fig:intro}A).

Here, we report a sparse mixture-of-experts graph-free transformer MLIP in which the feed-forward layer of each block is divided into experts and each atom is routed to exactly one expert per layer (Figure~\ref{fig:intro}B). We investigate two routing strategies: a fixed assignment based on chemical element (Figure~\ref{fig:intro}C) and a learned router with auxiliary-loss-free load balancing \cite{wang_auxiliary-loss-free_2024} (Figure~\ref{fig:intro}D). Rather than training the sparse MoE models from scratch, we construct them from a trained dense transformer, initializing each expert from a subset of the dense model's feed-forward hidden units with a procedure adapted from MoEfication \cite{zhang_moefication_2022}. We train dense models with 143M, 218M, and 1.28B parameters on the 4M subset of OMol25 and convert the largest one into sparse models with eight and sixteen experts, matching the active parameter counts of the two smaller dense models. We compare the accuracy of the sparse models against both dense models, benchmark inference speed at deployment scale, and evaluate their behavior in molecular dynamics, including the stability of simulations across OMol25 chemistry and the thermal unfolding of a gas-phase polyalanine helix. Together, these results demonstrate how sparse expert routing can improve the accuracy-efficiency tradeoff of MLIPs, enabling greater model capacity without a proportional increase in inference cost.

\section{Methods}

Our model builds on the graph-free transformer architecture of \citeauthor{kreiman_transformers_2026} \cite{kreiman_transformers_2026}, in which each atom is represented as a token and self-attention spans the entire molecule. We replace the feed-forward layer of each transformer block with a set of expert networks, routing each atom to exactly one expert per layer. Instead of training the sparse model from a random initialization, we construct it from a trained dense model through layer-wise distillation followed by fine-tuning; training from scratch yielded empirically worse results.

\subsection{Graph-free transformer}

The graph-free transformer represents each atom using its atomic number and Cartesian coordinates relative to the molecular centroid. Atomic numbers are mapped to learned embeddings, and coordinates are linearly projected into a feature space. These representations are concatenated with a learned vector shared across all atoms, such that each component occupies one third of the model width \cite{kreiman_transformers_2026}. No positional encoding is used, which preserves permutation equivariance with respect to atom ordering. Approximate rotational equivariance is learned through random rotations of training structures.

Molecular charge and spin multiplicity are represented by two additional tokens, alongside seven learned register tokens \cite{darcet_vision_2024}. All tokens are processed by $L$ transformer blocks following the LLaMA 2 architecture \cite{touvron_llama_2023, kreiman_transformers_2026}, with query-key normalization added for training stability \cite{henry_query-key_2020, dehghani_scaling_2023}. After the final block, an energy head predicts atomic energy contributions, which are summed to obtain the molecular energy. Following \citeauthor{kreiman_transformers_2026}, we train models with direct force prediction, using a separate head to predict the force on each atom \cite{rhodes_orb-v3_2025, kreiman_transformers_2026}.

\subsection{Sparse mixture-of-experts feed-forward layer}

We replace the feed-forward layer in each transformer block with $K$ smaller feed-forward networks, or experts, and route each atom through exactly one expert \cite{shazeer_outrageously_2017, fedus_switch_2022}. This allows the model to store the parameters of all $K$ experts while evaluating only one per atom. We refer to the parameters evaluated for each atom as active parameters, in contrast to the total parameters stored by the model. We investigate two strategies for assigning atoms to experts: fixed routing based on chemical element and learned routing based on atomic representations.

\textit{Element routing} assigns each atom to an expert based solely on its chemical element. For models with eight experts, hydrogen, carbon, nitrogen, and oxygen are each assigned a dedicated expert, while the remaining elements are grouped according to their positions in the periodic table (Table~S2). 
\textit{Learned routing} assigns atoms to experts based on their learned representations, allowing expert selection to depend on the chemical environment. A linear layer followed by a sigmoid activation produces a routing score $a_{ik}$ for atom $i$ and expert $k$. Each atom is assigned to the expert with the highest score after adding a load-balancing bias $\beta_k$:
\begin{equation}
e_i = \argmax_k \left( a_{ik} + \beta_k \right).
\end{equation}
The selected expert's output is then multiplied by its original routing score $a_{ie_i}$ \cite{deepseek-ai_deepseek-v3_2025}.

Without load balancing, routing tends to concentrate atoms in a small number of experts. To encourage more uniform utilization, we follow an auxiliary-loss-free balancing strategy that adjusts each expert's bias after every training step \cite{wang_auxiliary-loss-free_2024}. The bias is increased for experts receiving fewer than $1/K$ of the atoms in a training batch and decreased otherwise.

\subsection{Dense-to-sparse conversion}

We initialize sparse models from a trained dense model with the same total parameter count using layer-wise distillation. Previous work demonstrated that a dense transformer's feed-forward layers can be partitioned into smaller experts by grouping their hidden units \cite{zhang_moefication_2022}. However, in our model, each atom is processed by a single expert, and the dense layer's activations are not strictly sparse, so retaining only a subset of its hidden units does not fully reproduce its output. We therefore combine hidden-unit-based initialization with distillation to construct each expert.

To convert each feed-forward layer, we first assign atoms to experts according to their chemical element for element routing, or by  k-means clustering of their input representations into K clusters, one per expert, for learned routing. In the latter case, a router is pretrained to reproduce the cluster assignments. Each expert is then initialized using the dense layer's most active hidden units for its assigned atoms and trained to reproduce the original dense layer's output by minimizing the mean-squared error (additional details in Section~S4).

We apply this procedure sequentially from the first to the last transformer block, using 8,192 training molecules to collect atomic representations from the partially converted model. This ensures that each layer is fit to the inputs it will receive after conversion of the preceding layers. After all layers have been converted, the entire sparse model is fine-tuned on the training dataset.

\subsection{Model training}

All models are trained on the 4M training split of OMol25 \cite{levine_open_2025}, which contains 3.96 million structures computed at the $\omega$B97M-V/def2-TZVPD level of theory. Energies are referenced to per-element, charge, and spin contributions fitted by least squares to the training set (see Section~S3). Each structure is randomly rotated whenever it is sampled during training.

We train three dense models with identical architectures except for the width of their feed-forward layers: 143M parameters with a hidden width of 2048, 218M with 4096, and 1.28B with 32768. We distill the 1.28B-parameter model into three sparse models. Two models use eight experts of hidden width 4096, with element or learned routing, giving 218M active parameters per atom. The third model has sixteen experts of hidden width 2048 with learned routing, resulting in 143M active parameters. Each sparse model therefore has approximately the total parameter count of the largest dense model.

Models are trained by minimizing the sum of the per-atom energy mean absolute error and force $L_2$ error, each normalized by the corresponding standard deviation over the training set \cite{fu_learning_2025}. Weight matrices within the transformer blocks are optimized using Muon \cite{jordan_muon_2024}, with all remaining parameters optimized using AdamW \cite{loshchilov_decoupled_2019}. All models are trained with a batch size of 2,048 molecules using bf16 mixed precision.

The dense models are trained from random initialization in two stages: a cosine learning-rate schedule over 100 epochs, followed by continued training from the best first-stage checkpoint with a learning rate that is halved whenever the validation force error plateaus. Models are evaluated after each epoch on a fixed subset of 20,000 structures from the OMol25 validation split, which is used for checkpoint selection and learning-rate scheduling. Final accuracies are reported on the full validation split of 2.76 million structures.

Following dense-to-sparse conversion, the sparse models are fine-tuned using the same plateau-based learning-rate schedule as the second stage of dense training, but with a higher initial learning rate. Learning rates and other training hyperparameters are provided in Table~S1.

\section{Results}

\subsection{MoE conversion recovers most of the large model's accuracy at the small model's cost}

To assess whether sparse expert routing can improve the accuracy–efficiency tradeoff of MLIPs, we compare sparse models against dense baselines matched in total or active parameter count. Increasing the dense model size from 218M to 1.28B parameters substantially reduces force prediction errors on the OMol25 validation set (Table~\ref{tab:accuracy}). Converting the larger model into an eight-expert MoE with element routing recovers 81\% of this improvement while activating only as many parameters per atom as the smaller dense model. Learned routing recovers a smaller fraction of the improvement, although both the eight- and sixteen-expert configurations outperform their respective active-parameter-matched dense baselines. The accuracy of our largest dense model is comparable to the graph-free transformer of \citeauthor{kreiman_transformers_2026} \cite{kreiman_transformers_2026}, although equivariant graph-based models remain more accurate.

\begin{table}[!htbp]
\centering
\caption{Accuracy and inference time of models trained on the OMol25 4M split. Errors are mean absolute errors on the full OMol25 validation split; published values are from ref. \cite{kreiman_transformers_2026}. Time per atom is measured on one H100 GPU over 4,096 validation molecules (Section~S5). Parameters are total / active per atom, and K is the number of experts.}
\label{tab:accuracy}
\small
\begin{tabular}{lcccc}
\toprule
 & & & \multicolumn{2}{c}{Mean absolute error} \\
\cmidrule(lr){4-5}
Model & Parameters & Time per atom ($\mu$s) & Energy (meV) & Forces (meV/\AA) \\
\midrule
\multicolumn{5}{l}{\textit{This work}} \\
Dense & 143M / 143M & 2.76 & 124.2 & 25.46 \\
Dense & 218M / 218M & 3.66 & 115.7 & 24.27 \\
Dense & 1.28B / 1.28B & 16.20 & 88.2 & 18.94 \\
MoE, element routing, $K=8$ & 1.28B / 218M & 3.78 & 98.7 & 19.96 \\
MoE, learned routing, $K=8$ & 1.28B / 218M & 3.86 & 109.4 & 22.52 \\
MoE, learned routing, $K=16$ & 1.28B / 143M & 3.01 & 118.7 & 23.67 \\
\midrule
\multicolumn{5}{l}{\textit{Published}} \\
Transformer \cite{kreiman_transformers_2026} & 1.2B / 1.2B & 14.09 & 118.0 & 18.35 \\
eSEN-sm \cite{levine_open_2025} & 6.3M / 6.3M & 46.5 & 129.8 & 13.01 \\
\bottomrule
\end{tabular}

\end{table}

\begin{figure}[!htbp]
    \centering
    \includegraphics[width=\textwidth]{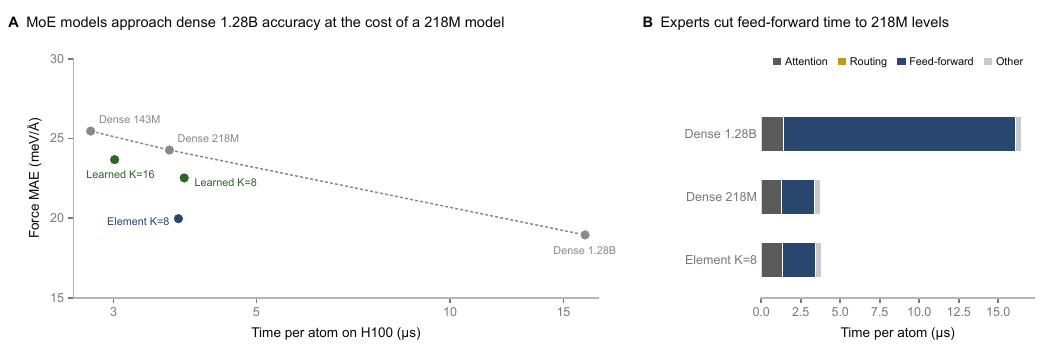}
    \caption{Sparse expert routing improves the accuracy–inference time tradeoff of graph-free transformer MLIPs. \textbf{A} Force mean absolute error on the full OMol25 validation set versus inference time per atom for dense and sparse models. \textbf{B} Breakdown of inference time into attention, feed-forward, routing, and other operations for the 218M and 1.28B dense models and the eight-expert element-routed model. Inference times were measured on a single NVIDIA H100 GPU over 4,096 OMol25 validation structures, at the fastest batch size for each model.}
    \label{fig:benchmark}
\end{figure}

The reduction in active parameters translates into substantial inference acceleration. On a single H100 GPU, the element-routed model runs 4.3 times faster than the 1.28B dense model, with only a modest increase in force error. Compared with the 218M dense model, it achieves an 18\% reduction in force error at only 3\% greater inference time (Figure~\ref{fig:benchmark}A). This acceleration comes from reducing the cost of feed-forward operations, which account for 89\% of the large dense model's inference time, to approximately that of the smaller dense model (Figure~\ref{fig:benchmark}B). Routing adds negligible overhead, less than 0.01 µs per atom, leaving attention and other shared operations as the primary limitation on further acceleration.

\newpage

\subsection{Routing scheme governs expert specialization and per-element accuracy}

\begin{figure}[!htbp]
    \centering
    \includegraphics[width=\textwidth]{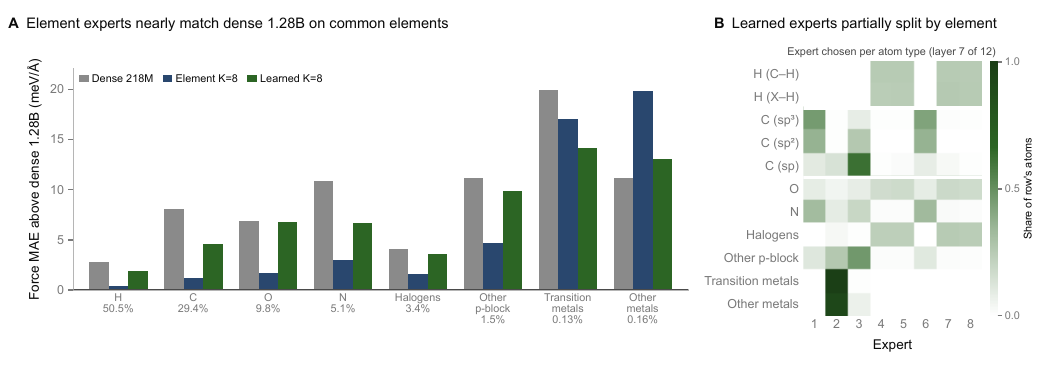}
    \caption{Element routing improves accuracy for abundant elements, while learned routing exhibits partial chemical specialization. \textbf{A} Force mean absolute error for each element group relative to the 1.28B dense model, comparing the 218M dense model with eight-expert MoE models using element and learned routing. Percentages indicate the fraction of atoms in each group in the OMol25 validation set. \textbf{B} Distribution of learned expert assignments across chemical elements and bonding environments in transformer layer 7 of 12; this layer showed the most specialization with respect to element identity. Each row is normalized to show the fraction of atoms in that category assigned to each expert.}
    \label{fig:interp}
\end{figure}

To understand the differences between routing strategies, we examine force prediction errors across chemical elements (Figure~\ref{fig:interp}A). For hydrogen, carbon, oxygen, and nitrogen, which together account for approximately 95\% of atoms in the validation set, element routing achieves force errors within 3 meV/\AA~of the 1.28B dense model, outperforming both the smaller dense model and learned routing. However, this advantage diminishes for less abundant elements, particularly metals, where element routing can perform worse than the 218M dense model. This contrast suggests that dedicating expert capacity to individual elements is effective when sufficient training data are available, but can limit performance for elements represented by relatively few examples.

Unlike element routing, learned routing can distribute atoms across experts independently of their chemical identity. Analysis of expert assignments reveals partial specialization by element and chemical environment (Figure~\ref{fig:interp}B). In intermediate transformer layers, carbon atoms are separated by hybridization, whereas hydrogen atoms are distributed across several experts regardless of their bonding environment. This specialization varies across the network, with early layers routing atoms primarily by their position relative to the molecular centroid and later layers showing stronger dependence on chemical element (Figure~S1). The lower accuracy of learned routing may reflect a tradeoff between chemical specialization and balanced expert utilization. Unlike fixed element routing, the learned router is encouraged to distribute atoms evenly across experts, potentially limiting the degree to which individual experts can specialize in abundant elements.

\subsection{Sparse expert routing preserves molecular dynamics stability and structural behavior}

\begin{figure}[!htbp]
    \centering
    \includegraphics[width=\textwidth]{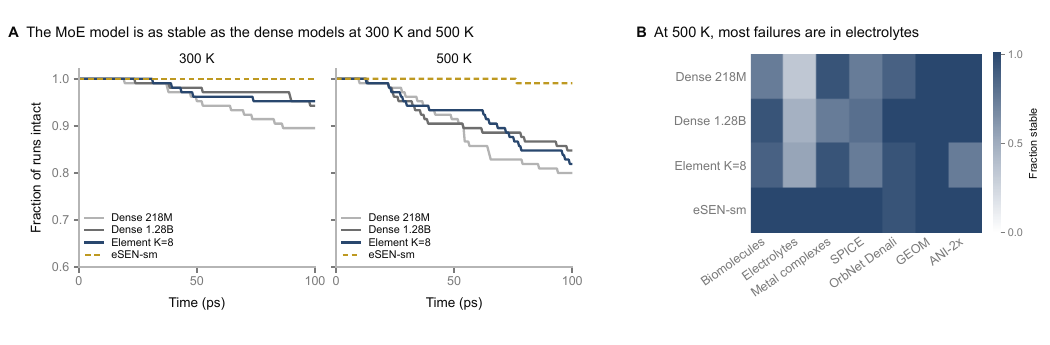}
    \caption{Sparse expert routing preserves molecular dynamics stability across diverse chemical systems. \textbf{A} Fraction of simulations remaining stable over 100 ps at 300 and 500 K for the 218M and 1.28B dense models, eight-expert element-routed MoE, and eSEN-sm. Three independent Langevin simulations were performed for each of 35 structures sampled from seven OMol25 validation sources. Simulations were considered failed following criteria adapted from previous MLIP stability benchmarks \cite{fu_forces_2022, wehrhan_mlipaudit_2025}, including temperature divergence and substantial disruption of covalent bonding. \textbf{B} Fraction of simulations remaining stable at 500 K, grouped by OMol25 dataset source.}
    \label{fig:stability}
\end{figure}

Accurate energies and forces on held-out structures do not guarantee stable molecular dynamics \cite{fu_forces_2022}, an important property for an MLIP. We therefore performed Langevin simulations using the element-routed MoE, the 218M and 1.28B dense models, and  eSEN-sm across diverse chemical systems from the OMol25 validation set. Unlike our models, which were trained on the OMol25 4M subset, the eSEN-sm checkpoint used for dynamics was trained on the full OMol25 training dataset (over 101 million structures) and serves as a reference for a more extensively trained foundation MLIP. We evaluated 35 structures spanning seven dataset sources, conducting three 100 ps simulations per structure at both 300 and 500 K. Following established MLIP stability benchmarks \cite{fu_forces_2022, wehrhan_mlipaudit_2025}, simulations were considered stable if they completed without temperature divergence or substantial disruption of covalent bonding (Section~S7). The element-routed model maintained stability comparable to the 1.28B dense model and outperformed the 218M dense model at both temperatures (Figure~\ref{fig:stability}A). eSEN-sm exhibited the highest overall stability, particularly at 500 K. Failures at elevated temperature were concentrated in electrolyte systems (Figure~\ref{fig:stability}B).

\begin{figure}[!htbp]
    \centering
    \includegraphics[width=\textwidth]{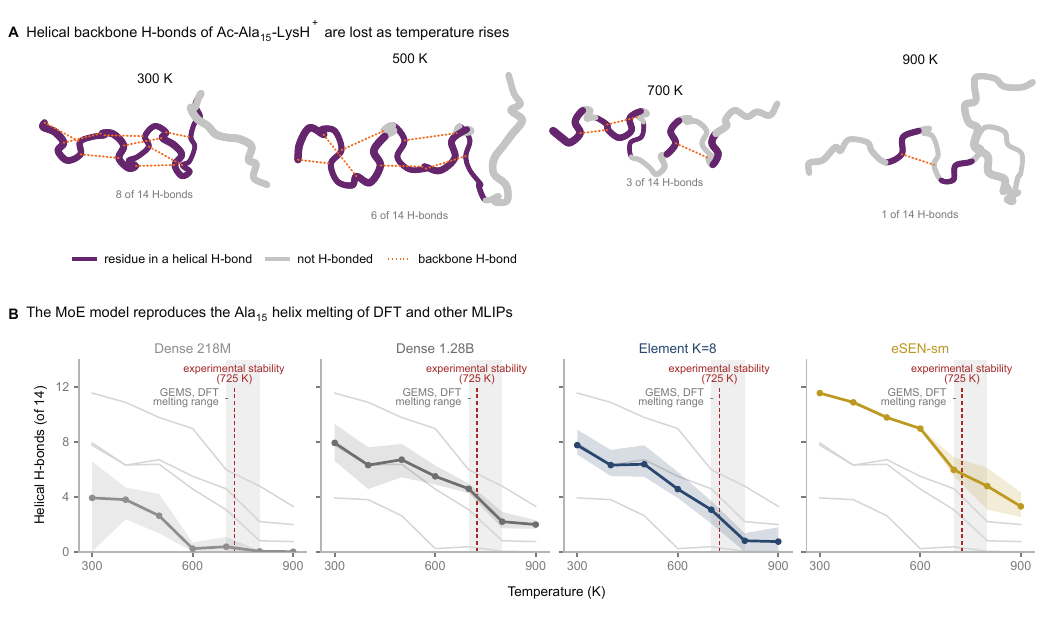}
    \caption{Sparse expert routing preserves the thermal unfolding behavior of a gas-phase polyalanine helix. \textbf{A} Representative structures of Ac-Ala$_{15}$-LysH$^+$ from molecular dynamics simulations with the eight-expert element-routed model at different temperatures. Backbone hydrogen bonds characteristic of $\alpha$- and $3{10}$-helices are highlighted. \textbf{B} Average number of helical backbone hydrogen bonds as a function of temperature for the 218M and 1.28B dense models, eight-expert element-routed MoE, and eSEN-sm. Shaded regions indicate the unfolding range reported in previous DFT and GEMS simulations \cite{tkatchenko_unraveling_2011, unke_biomolecular_2024}, and dashed vertical lines mark the experimental stability limit of 725 K observed in ion-mobility measurements \cite{kohtani_mobile_2004}.}
    \label{fig:md}
\end{figure}

To assess whether the force accuracy of the element-routed MoE translates into consistent predictions of molecular structural behavior, we investigate the thermal unfolding of gas-phase Ac-Ala$_{15}$-LysH$^+$, a helical peptide previously studied by experiment, density functional theory (DFT), and other MLIPs \cite{kohtani_mobile_2004, tkatchenko_unraveling_2011, unke_biomolecular_2024}. Ion-mobility experiments show that the helix remains intact up to 725 K before the ions fragment, although the millisecond experimental timescale prevents direct comparison with molecular dynamics simulations. Previous DFT and GEMS simulations predict substantial loss of helical structure between 600 and 800 K. We performed three 500 ps simulations at temperatures between 300 and 900 K, monitoring backbone hydrogen bonds characteristic of $\alpha$- and $3_{10}$-helices (Figure~\ref{fig:md}; Section~S8).  eSEN-sm retains more helical structure at all temperatures than the other models. The element-routed model closely follows the 1.28B dense model at lower temperatures and loses most of its helical structure between 600 and 800 K, consistent with previous computational studies. In contrast, the 218M dense model loses helical structure at substantially lower temperatures, indicating that sparse routing preserves much of the larger model's structural behavior at nearly the inference cost of the smaller one. In both molecular dynamics case studies, the MoE model yields a smaller speedup than reported in Figure~\ref{fig:benchmark}A because the systems are too small to saturate the GPU. Molecular dynamics throughput at various system sizes can be found in Table~S5.

\section{Conclusion}

We developed a sparse mixture-of-experts graph-free transformer MLIP by converting the feed-forward layers of a trained dense model into smaller experts, with each atom routed to a single expert per layer. Element-based routing recovered 81\% of the force accuracy improvement achieved by increasing dense model size from 218M to 1.28B parameters, while running 4.3 times faster than the larger model and at nearly the speed of the smaller one. Learned routing also improved upon dense models with comparable active parameter counts. However, its gains were smaller, which may reflect a tradeoff between chemical specialization and balanced expert utilization. These improvements extended to molecular dynamics, where the sparse element-routed model maintained stability comparable to the larger dense model and reproduced thermal unfolding behavior of a gas-phase polyalanine helix consistent with previous computational studies.

Our results also highlight several opportunities for further improving the accuracy and efficiency of graph-free transformer MLIPs. Although element routing performs well for abundant elements, experts assigned to rare elements receive relatively little training data, suggesting that shared experts or more flexible routing strategies could improve their accuracy \cite{dai_deepseekmoe_2024}. Further, although sparse routing substantially reduces feed-forward computation, global self-attention retains quadratic scaling with system size and becomes an increasingly important bottleneck for larger molecular systems. Distance-based sliding-window attention could reduce this scaling by restricting attention to spatially nearby atoms while retaining the benefits of sparse feed-forward computation. Despite these limitations, sparse expert routing offers a promising approach to scaling MLIPs toward greater accuracy and chemical generality without a proportional increase in the computational cost.

\section{Acknowledgments}

This work was funded by the National Science Foundation under Grant No. CHE-2202693 as part of the Center for Computer-Assisted Synthesis. This work also used DeltaAI at University of Illinois Urbana-Champaign's National Center for Supercomputing Applications (NCSA) through allocation CHE-260245 from the Advanced Cyberinfrastructure Coordination Ecosystem: Services \& Support (ACCESS) program, which is supported by U.S. National Science Foundation grants 2138259, 2138286, 2138307, 2137603, and 2138296. This work was also supported by Advanced Micro Devices, Inc. under the AMD University Program’s AI \& HPC Cluster.

\section*{Supporting Information Available}

Additional implementation details, hyperparameters, and detailed results.

\section*{Data Availability Statement}

The code and data that support the findings of this study are openly available at \url{https://github.com/ncasetti7/sparse_moe_mlip}

%%%%%%%%%%%%%%%%%%%%%%%%%%%%%%%%%%%%%%%%%%%%%%%%%%%%%%%%%%%%%%%%%%%%%
%% If you are using classical BibTeX rather than biblatex,
%% remove the \printbibliography and uncomment the \bibliograpy one
%%%%%%%%%%%%%%%%%%%%%%%%%%%%%%%%%%%%%%%%%%%%%%%%%%%%%%%%%%%%%%%%%%%%%
\printbibliography
%\bibliography{references.bib}

\newpage

\section{TOC Graphic}

\begin{figure}[!htbp]
    \centering
    \fbox{\includegraphics[width=3.25in]{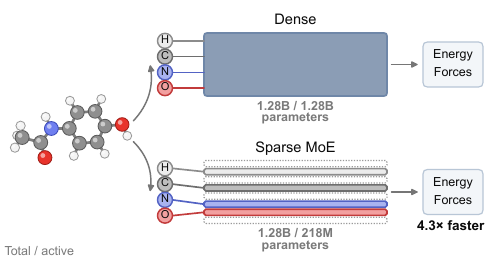}}
    \label{fig:toc}
\end{figure}

\AddToHook{enddocument/afteraux}{\immediate\write18{cp output.aux main.aux}}
\end{document}

\maketitle

\newpage

\tableofcontents{}

\newpage

\section{Default hyperparameters}

Table~\ref{tab:hyperparameters} summarizes the architecture and training hyperparameters of the models evaluated in this work. All models share the same attention layers, embeddings, and output heads, differing only in their feed-forward layers and routing mechanisms.

\begin{table}[!htbp]
\centering
\caption{Model and training hyperparameters. Learning rates are given as AdamW / Muon; Muon updates the weight matrices inside the transformer blocks and AdamW updates all other parameters. Epochs refer to passes over the 3.96M-structure OMol25 4M training split.}
\label{tab:hyperparameters}
\small
\resizebox{\textwidth}{!}{%
\begin{tabular}{lcccccc}
\toprule
 & \multicolumn{3}{c}{Dense} & \multicolumn{3}{c}{MoE} \\
\cmidrule(lr){2-4}\cmidrule(lr){5-7}
 & 143M & 218M & 1.28B & Element, $K = 8$ & Learned, $K = 8$ & Learned, $K = 16$ \\
\midrule
\multicolumn{7}{l}{\textit{Architecture}} \\
Model width $d$ & \multicolumn{6}{c}{1024} \\
Transformer blocks $L$ & \multicolumn{6}{c}{12} \\
Attention heads & \multicolumn{6}{c}{8} \\
Register tokens & \multicolumn{6}{c}{7} \\
Feed-forward hidden width & 2048 & 4096 & 32768 & 4096 per expert & 4096 per expert & 2048 per expert \\
Total parameters & 142.9M & 218.4M & 1276.1M & 1276.1M & 1276.2M & 1276.4M \\
Active parameters & 142.9M & 218.4M & 1276.1M & 218.4M & 218.5M & 143.1M \\
\midrule
\multicolumn{7}{l}{\textit{Full-model optimization (all stages)}} \\
Batch size (molecules) & \multicolumn{6}{c}{2048} \\
Weight decay & \multicolumn{6}{c}{0.1 / 0.1} \\
Gradient clipping (norm) & \multicolumn{6}{c}{10} \\
Energy : force loss weight & \multicolumn{6}{c}{1 : 1} \\
Training precision & \multicolumn{6}{c}{bf16 mixed precision} \\
\midrule
\multicolumn{7}{l}{\textit{Training from random initialization}} \\
Peak learning rate & \multicolumn{3}{c}{$3.13\times10^{-5}$ / $1.25\times10^{-3}$} & \multicolumn{3}{c}{--} \\
Warmup & \multicolumn{3}{c}{2.5\% of training} & \multicolumn{3}{c}{--} \\
Schedule & \multicolumn{3}{c}{cosine decay to 5\% of peak over 100 epochs} & \multicolumn{3}{c}{--} \\
\midrule
\multicolumn{7}{l}{\textit{Dense-to-MoE conversion (Section S4)}} \\
Calibration molecules & \multicolumn{3}{c}{--} & \multicolumn{3}{c}{8,192} \\
Calibration atoms per element group & \multicolumn{3}{c}{--} & \multicolumn{3}{c}{40,000} \\
\midrule
\multicolumn{7}{l}{\textit{Continued training (dense) and fine-tuning after conversion (MoE)}} \\
Initialization & \multicolumn{3}{c}{best checkpoint of the stage above} & \multicolumn{3}{c}{converted Dense 1.28B} \\
Initial learning rate & \multicolumn{3}{c}{$4.88\times10^{-7}$ / $1.95\times10^{-5}$} & \multicolumn{3}{c}{$3.91\times10^{-6}$ / $1.56\times10^{-4}$} \\
Warmup (epochs) & \multicolumn{3}{c}{1.2} & \multicolumn{3}{c}{1} \\
Halving patience (epochs) & \multicolumn{6}{c}{3} \\
Minimum improvement & \multicolumn{6}{c}{1\% of the validation force error} \\
Maximum halvings & \multicolumn{3}{c}{6} & \multicolumn{3}{c}{11} \\
\bottomrule
\end{tabular}}
\end{table}

\newpage

\section{Element grouping in element routing MoE model}

\begin{table}[!htbp]
\centering
\caption{Assignment of elements to experts for element routing with eight experts. Elements are listed in order of atomic number. The charge, spin, and register tokens pass through the same layers and are processed by expert 1.}
\label{tab:element_groups}
\small
\begin{tabular}{clp{0.55\textwidth}}
\toprule
Expert & Group & Elements \\
\midrule
1 & Hydrogen & H \\
2 & Carbon & C \\
3 & Oxygen & O \\
4 & Nitrogen & N \\
5 & Halogens & F, Cl, Br, I, At \\
6 & Other p-block elements and noble gases & He, B, Ne, Si, P, S, Ar, Ge, As, Se, Kr, Sb, Te, Xe, Rn \\
7 & Transition metals, lanthanides, and actinides & Sc, Ti, V, Cr, Mn, Fe, Co, Ni, Cu, Zn, Y, Zr, Nb, Mo, Tc, Ru, Rh, Pd, Ag, Cd, La, Ce, Pr, Nd, Pm, Sm, Eu, Gd, Tb, Dy, Ho, Er, Tm, Yb, Lu, Hf, Ta, W, Re, Os, Ir, Pt, Au, Hg, Ac, Th, Pa, U, Np, Pu, Am, Cm, Bk, Cf, Es \\
8 & Alkali, alkaline-earth, and post-transition metals & Li, Be, Na, Mg, Al, K, Ca, Ga, Rb, Sr, In, Sn, Cs, Ba, Tl, Pb, Bi, Po, Fr, Ra \\
\bottomrule
\end{tabular}
\end{table}
\clearpage

\section{Energy referencing}
\label{sec:energy_reference}

Total DFT energies are dominated by atomic contributions and grow with the number of atoms in the molecule, so models are trained on energies measured relative to a linear baseline. Subtracting fitted per-element reference energies in this way is common practice in training MLIPs \cite{levine_open_2025, wood_uma_2026}. The baseline energy of a molecule with atomic numbers $\{Z_i\}$, total charge $q$, and spin multiplicity $M$ is
\begin{equation}
E_\mathrm{ref} = \sum_i \varepsilon_{Z_i} + a\,q + b\,q^2 + c\,(M - 1),
\end{equation}
where $\varepsilon_Z$ is a reference energy for each element and $a$, $b$, and $c$ account for the shift in energy between charge and spin states, which the per-element terms alone cannot represent. The coefficients are fitted by least squares to the DFT energies of 200,000 molecules sampled at random from the training set. Models are trained to predict $E - E_\mathrm{ref}$, and $E_\mathrm{ref}$ is added back to the prediction at evaluation. Since the baseline does not depend on the atomic positions, it does not change the forces.
\clearpage

\section{Dense-to-MoE conversion}
\label{sec:conversion}

Each MoE model is constructed from the trained 1.28B dense model by converting its transformer blocks sequentially, from first to last. We select 8,192 training molecules stratified across OMol25 sources and save the representations entering the first transformer block. For each block, we collect the per-atom inputs to its feed-forward layer after passing the saved representations through the preceding, already converted blocks. We retain at most 40,000 atoms per element group to prevent abundant elements from dominating the fit and reserve 15\% of these atoms for validation. The regression targets are the outputs of the original dense feed-forward layer evaluated on the same inputs.

Atoms are assigned to experts according to their element groups for element routing or by clustering their representations for learned routing. For the latter, we use $k$-means clustering with $k$-means++ initialization and 30 iterations, then train a linear router to reproduce the cluster assignments using cross-entropy loss (Adam, learning rate $10^{-2}$, 500 steps). Router weights are rescaled so that the median selected-expert routing logit is 3, corresponding to a sigmoid score of approximately 0.95, and the load-balancing biases are initialized to zero. Atoms are subsequently assigned to experts using the fitted router. Each expert is initialized from the most active hidden units of the corresponding dense layer, which uses a gated feed-forward network:

\begin{equation}
    \mathrm{FFN}(x)=\left[\mathrm{SiLU}(xW_g+b_g)\odot(xW_v+b_v)\right]W_2+b_2.
\end{equation}

We rank the dense layer's hidden units by their mean absolute activation over the atoms assigned to that expert and copy the gate and value weights of the top 4,096 units (eight experts) or 2,048 units (sixteen experts). The expert's output weights $W_2$ and bias $b_2$ are then initialized by ridge regression against the dense layer's outputs. The regularization strength is selected by minimizing held-out error among $\{10^{-3},10^{-2},10^{-1},1\}$ times the mean diagonal of the Gram matrix using the held-out atoms. Finally, all expert weights are optimized to minimize the mean-squared error against the dense layer's outputs, including multiplication by the routing score for learned routing (Adam, learning rate $10^{-4}$ with cosine decay, 600 steps using batches of 4,096 atoms). We retain the weights with the lowest held-out error, insert the converted layer into the model, and propagate the cached representations through it before converting the next block. After all twelve blocks are converted, the full model is fine-tuned on the training set.

\clearpage

% ---------------------------------------------------------------------------------------------
\section{Evaluation and inference timing}
\label{sec:timing}

Errors for our models in Table 1 are computed on the full OMol25 validation split (2,762,021 structures), with energy errors evaluated after restoring the reference energies (Section~\ref{sec:energy_reference}). Published errors for the graph-free transformer and eSEN-sm are taken from Table 1 of Kreiman et al. \cite{kreiman_transformers_2026}. Both models were trained on the OMol25 4M subset and evaluated on the same validation split.

Inference times are measured on a single NVIDIA H100 80GB GPU using TF32 matrix multiplication over 4,096 validation molecules (418,043 atoms), sampled across OMol25 sources. Molecules are sorted by size and packed into batches with a maximum number of tokens, including atomic, charge, spin, and register tokens. Batches are copied to GPU memory before timing to exclude host-to-device transfer, and each measurement consists of one warm-up pass followed by three timed passes. This is to reflect per-step inference costs that could be expected during full molecular dynamics simulations that would reside entirely on GPU. We report the median time per atom at the fastest tested batch size for each model (Table~\ref{tab:timing}). Published models are benchmarked using their authors' implementations on the same molecules and GPU. The graph-free transformer of \citeauthor{kreiman_transformers_2026} \cite{kreiman_transformers_2026} is evaluated using its 1.2B architecture with the same batching procedure as our models, including only the network and its prediction heads. This benchmark was performed with randomized weights because its trained checkpoint was unavailable. For eSEN-sm \cite{fu_learning_2025}, we use the released direct-force checkpoint trained on the full OMol25 dataset \cite{levine_open_2025}, since a checkpoint trained on the 4M subset is unavailable. eSEN-sm is evaluated using fairchem \cite{wood_uma_2026}, including graph construction during inference.

We decompose inference time into attention, routing, feed-forward, and other operations by recording CUDA events at the boundaries of each component within every transformer block (Figure 2B). Routing includes computing expert scores and gathering atoms by expert, while other operations include embeddings, normalization, residual connections, and output heads. Component timings sum to within 2\% of the total inference time. We use the same profiling procedure for Figure 1A: feed-forward layers account for 89\% of inference time in the 1.28B dense transformer, whereas atom-wise operations account for 0.4\% of eSEN-sm inference time, with the remaining cost dominated by edge-wise convolutions and graph construction.

\begin{table}[!htbp]
\centering
\caption{Inference time per atom of the models in Table~1 at the fastest of the maximum batch sizes tested. Batch sizes are padded tokens per batch, or atoms per batch for eSEN-sm, whose batches are graphs. The model from \citeauthor{kreiman_transformers_2026} was timed with random weights.}
\label{tab:timing}
\small
\begin{tabular}{lccc}
\toprule
Model & Batch sizes tested & Fastest batch size & Time per atom ($\mu$s) \\
\midrule
Dense 143M & 8k--256k tokens & 32k tokens & 2.76 \\
Dense 218M & 8k--256k tokens & 32k tokens & 3.66 \\
Dense 1.28B & 8k--128k tokens & 64k tokens & 16.20 \\
MoE, element routing, $K = 8$ & 8k--256k tokens & 64k tokens & 3.78 \\
MoE, learned routing, $K = 8$ & 8k--256k tokens & 64k tokens & 3.86 \\
MoE, learned routing, $K = 16$ & 8k--256k tokens & 128k tokens & 3.01 \\
\midrule
\citeauthor{kreiman_transformers_2026}, 1.2B & 8k--256k tokens & 16k tokens & 14.09 \\
eSEN-sm, 6.3M & 4k--32k atoms & 16k atoms & 46.5 \\
\bottomrule
\end{tabular}
\end{table}
\clearpage

% ---------------------------------------------------------------------------------------------
\section{Analysis of learned routing}
\label{supp-sec:routing}

To characterize the properties associated with expert selection, we routed 2,048 validation molecules (212,311 atoms), stratified across OMol25 sources, through the learned-routing model with eight experts and recorded the expert selected for every atom in every layer. Register, charge, and spin tokens are excluded from this analysis. For an atomic descriptor $D$, we quantified its association with expert assignment in layer $l$ using the normalized mutual information $I(e_l; D)/H(e_l)$, where $e_l$ is the selected expert, $H$ is the entropy over atoms, and $I$ is the mutual information. We consider the atom's element and its direction from the molecular centroid, defined as the half-axis ($\pm x$, $\pm y$, or $\pm z$) along which its centered position has the largest component. In Figure~3B, carbon atoms are divided by hybridization according to their number of neighbors within 1.2 times the sum of covalent radii (four, sp$^3$; three, sp$^2$; two or fewer, sp), and hydrogen atoms by whether they are bonded to an atom other than carbon.

\begin{figure}[!htbp]
\centering
\includegraphics[width=\textwidth]{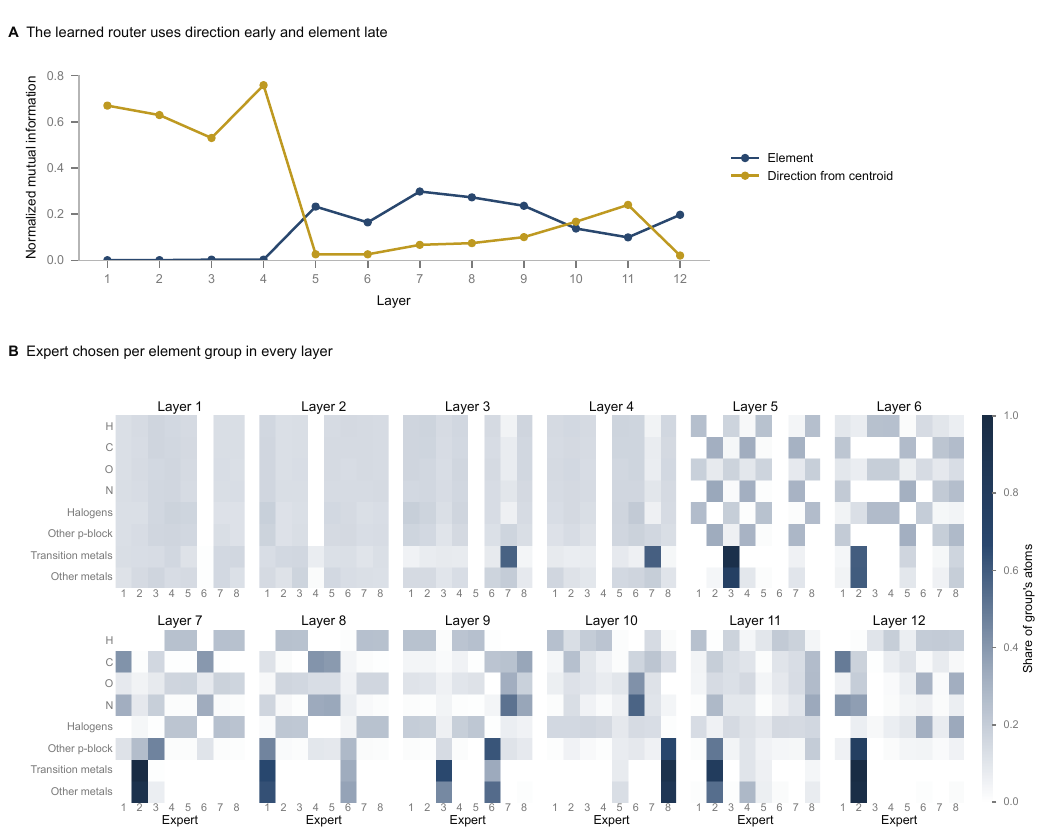}
\caption{Routing decisions of the learned-routing model with eight experts. \textbf{A} Share of the entropy of the expert assignment explained by the atom's element and by its direction from the molecular centroid in each layer. \textbf{B} Fraction of the atoms of each element group assigned to each expert in each layer. Element groups are defined in Table~\ref{tab:element_groups}.}
\label{fig:routing}
\end{figure}
\clearpage
% ---------------------------------------------------------------------------------------------
\section{Molecular dynamics stability}
\label{sec:stability}

We selected five structures from each of seven sources in the OMol25 validation split: biomolecules, electrolytes, metal complexes, SPICE, OrbNet Denali, GEOM, and ANI-2x. The reactivity source was excluded because its structures sample bond breaking by design. For each source, structures containing 10–300 atoms were divided into five bins according to the quintiles of their size distribution, and one structure was randomly selected from each bin. Structures containing a hydrogen atom farther than 2.5 Å from every heavy atom were excluded because they would satisfy the hydrogen-detachment failure criterion before simulation.

Each structure was first relaxed with each model with FIRE \cite{bitzek_structural_2006} for up to 300 steps or until the maximum force fell below 0.05~eV/\AA{}. We then ran three Langevin simulations of 100~ps at each of 300 and 500~K with a BAOAB integrator \cite{leimkuhler_efficient_2016}, a time step of 0.5~fs, and a friction coefficient of 0.01~fs$^{-1}$, starting from velocities drawn from the Maxwell--Boltzmann distribution with the center-of-mass motion removed. eSEN-sm was run through fairchem using the released direct-force checkpoint trained on all of OMol25.

Simulations continued after a failure so that all criteria could be evaluated over the full trajectory. A simulation was counted as failed at the first time any of the following occurred: (i) the temperature exceeded the target temperature by more than 10,000~K or increased 100-fold between consecutive log steps (every 50~fs) \cite{wehrhan_mlipaudit_2025}; (ii) a hydrogen atom became persistently detached, remaining farther than 2.5~\AA{} from every heavy atom until the end of the simulation \cite{wehrhan_mlipaudit_2025}; or (iii) a covalent bond between two heavy non-metal atoms deviated from its reference length by more than 0.5~\AA{} \cite{fu_forces_2022}. Covalent bonds were identified in the relaxed structure from covalent radii, and reference lengths were averaged over the first five saved frames. Bonds involving metal atoms were excluded because metal--ligand coordination rearranges during normal dynamics. Proton transfer between heavy atoms, defined as a hydrogen atom whose nearest heavy atom differs from its initial partner for at least 1~ps, was recorded but not counted as a failure. Table~\ref{tab:stability} gives the number of stable simulations for each source.

% WARNING: records still contain biomolecules_2 (to be replaced by biomolecules_2b)
\begin{table}[!htbp]
\centering
\caption{Stable simulations for each OMol25 source, out of three 100 ps Langevin simulations of each of five structures per source. Failure criteria are given in Section~\ref{supp-sec:stability}.}
\label{tab:stability}
\small
\resizebox{\textwidth}{!}{%
\begin{tabular}{lcccccccc}
\toprule
 & \multicolumn{4}{c}{300 K} & \multicolumn{4}{c}{500 K} \\
\cmidrule(lr){2-5}\cmidrule(lr){6-9}
Source & Dense 218M & Dense 1.28B & MoE, element & eSEN-sm & Dense 218M & Dense 1.28B & MoE, element & eSEN-sm \\
\midrule
Biomolecules & 13/15 & 15/15 & 15/15 & 15/15 & 11/15 & 14/15 & 13/15 & 15/15 \\
Electrolytes & 10/15 & 10/15 & 13/15 & 15/15 & 5/15 & 7/15 & 8/15 & 15/15 \\
Metal complexes & 12/15 & 15/15 & 14/15 & 15/15 & 14/15 & 11/15 & 14/15 & 15/15 \\
SPICE & 14/15 & 15/15 & 15/15 & 15/15 & 11/15 & 12/15 & 11/15 & 15/15 \\
OrbNet Denali & 15/15 & 15/15 & 15/15 & 15/15 & 13/15 & 15/15 & 14/15 & 14/15 \\
GEOM & 15/15 & 15/15 & 15/15 & 15/15 & 15/15 & 15/15 & 15/15 & 15/15 \\
ANI-2x & 15/15 & 14/15 & 13/15 & 15/15 & 15/15 & 15/15 & 11/15 & 15/15 \\
\midrule All & 94/105 & 99/105 & 100/105 & 105/105 & 84/105 & 89/105 & 86/105 & 104/105 \\
\bottomrule
\end{tabular}}
\end{table}
\clearpage
% ---------------------------------------------------------------------------------------------
\section{Ac-Ala$_{15}$-LysH$^+$ simulations}
\label{sec:ala15}

Ac-Ala$_{15}$-LysH$^+$, with an acetylated N terminus, a free C-terminal carboxylic acid, and a protonated lysine side chain (total charge +1), was built in RDKit \cite{rdkit} as an ideal $\alpha$-helix with backbone dihedral angles $\phi = -57^\circ$, $\psi = -47^\circ$, and $\omega = 180^\circ$. The structure was relaxed with MMFF94 \cite{halgren_merck_1996} with these dihedrals restrained, and then relaxed with each model as in Section~\ref{sec:stability}. For each model, we ran three 500~ps Langevin simulations at each temperature from 300 to 900~K in steps of 100~K, with the integrator and settings of Section~\ref{sec:stability}. 

Backbone hydrogen bonds were identified with the criteria of \citeauthor{baker_hydrogen_1984} \cite{baker_hydrogen_1984}, an H$\cdots$O distance below 2.5~\AA{} and an N--H$\cdots$O angle above 120$^\circ$, between the carbonyl oxygen of residue $i$ and the amide hydrogen of residue $i+4$ ($\alpha$) or $i+3$ (3$_{10}$). For each of the 14 carbonyl acceptors that can form these hydrogen bonds, we counted the frames in which it forms either type, because $\alpha$ and 3$_{10}$ hydrogen bonds interconvert on a timescale of tens of picoseconds. The total number of helical hydrogen bonds was averaged over frames from 100 to 500~ps.
\clearpage

\section{Molecular dynamics throughput}

The speedup is largest for systems of a few thousand atoms; beyond this, global self-attention, whose cost grows quadratically with the number of atoms, dominates inference time.

\begin{table}[!htbp]
\centering
\caption{Molecular dynamics simulation speed (ns/day) of non-periodic water droplets of increasing size on one NVIDIA RTX PRO 6000 Blackwell GPU using the Langevin integrator and 0.5~fs time step of the simulations in the main text. Each value is the mean over 1,000 steps of a single simulation; all simulations were run on the same GPU. The last column gives the speedup of the MoE model over the 1.28B-parameter dense model.}
\label{tab:md_speed}
\small
\begin{tabular}{rcccc}
\toprule
Atoms & Dense 218M & MoE, element routing, $K = 8$ & Dense 1.28B & Speedup \\
\midrule
300 & 5.5 & 4.8 & 2.7 & 1.8 \\
999 & 3.9 & 3.6 & 1.3 & 2.7 \\
3,000 & 1.3 & 1.4 & 0.48 & 2.9 \\
9,999 & 0.27 & 0.27 & 0.12 & 2.2 \\
30,000 & 0.036 & 0.036 & 0.025 & 1.5 \\
\bottomrule
\end{tabular}
\end{table}
\clearpage

\printbibliography

\AddToHook{enddocument/afteraux}{\immediate\write18{cp output.aux supplementary.aux}}